\pdfoutput=1
\documentclass{article}
\usepackage[preprint]{neurips_2025}
\usepackage[utf8]{inputenc}
\usepackage[T1]{fontenc}
\usepackage{amsmath,amssymb}
\usepackage{booktabs}
\usepackage{xcolor}
\usepackage{url}
\usepackage{placeins}
\usepackage{graphicx}
\usepackage{tikz}
\usetikzlibrary{arrows.meta,positioning}

\newcommand{\bpsom}{BP-SOM}

\title{Extracting Token-Level Rules from Frozen Transformers with \bpsom{}}
\author{Antal van den Bosch\\ Utrecht University\\ \texttt{a.p.j.vandenbosch@uu.nl}}

\begin{document}
\maketitle

\begin{abstract}
We revisit \bpsom{}, a learning algorithm from the 1990s that trains a hidden layer together with a
self-organising map (SOM) of its activations, as a tool for reading a frozen Transformer. A small
probe, shared by all layers, assigns every token an evidence vector; a sentence is classified by the
sum of its tokens' evidence, so the probe learns from sentence labels which tokens matter. The SOM
turns the probe's hidden layer into $20 \times 20$ discrete cells. Cells whose tokens come almost only from
sentences of one class become \emph{class cells}. On sentiment (SST-2), question classification
(TREC) and subject--verb agreement in GPT-2, class cells are 90--98\% precise, and removing their
tokens from the input changes the decision two to five times as often as removing random tokens. In
GPT-2, swapping the grammatical number of the tokens in class cells flips the model's own next-token
choice in 96\% of prompts, against 27\% for random tokens. Two case studies show that the cell of a
token is determined by its context in a way that can be tested by deletion: a quantity word after
\emph{how} moves it from a description cell to a numeric cell, and a negator before a polar word
removes it from its polarity cell without moving it to the opposite one. We also report what does
not work. Class cells select the same tokens as the probe's own strongest evidence, the \bpsom{}
training signal helps over a silent SOM on only part of the measures, and on natural language
inference no class cell forms at all.
\end{abstract}

\section{Introduction}

A probing classifier tells us that a property can be read from a layer of a model
\citep{belinkov2022probing}. It does not tell us which tokens carry the property, and it gives no
vocabulary in which to state what it found. Rule extraction offers such a vocabulary, but needs
discrete units to state rules over \citep{craven1996extracting}.

\bpsom{} \citep{weijters1995bpsom,weijters1997behavioral} was designed to produce such units. It
trains a hidden layer with back-propagation while a self-organising map \citep{kohonen2001self}
is fitted to the layer's activations. Each map cell is labelled with the class of the training
items that fall on it, and the error signal of each item is mixed with a second signal that pulls
its activation towards the nearest cell that reliably carries its class. The result is a hidden
layer of which the activations cluster by class, and a map of which the cells can be read as conditions in rules
\citep{weijters1998interpretable,weijters1999interpreting}.

We apply this idea to a frozen Transformer, at the level of tokens. The setting raises a problem
that the original work, on fixed-size inputs, did not have: labels exist for sentences, not for
tokens. %
We therefore let the probe decide which tokens carry evidence, by
multiple-instance learning \citep{ilse2018attention}: each token emits an evidence vector, the
sentence prediction is the sum, and a sparsity penalty pushes uninformative tokens to zero. Only
tokens with evidence take part in the labelling of the map.

Our contributions are the following.
\begin{itemize}
\item A token-level \bpsom{} probe for frozen Transformers: one probe and one map shared by all
layers, so that the cell of a token can be followed up the layers (Section~\ref{sec:method}).
\item An evaluation on three tasks and two models (BERT as a prototypical encoder, 
GPT-2 as decoder) that tests the extracted class
cells by intervening on the input, and in GPT-2 by reading the effect from the model's own output
(Sections~\ref{sec:results} and~\ref{sec:gpt}).
\item Two case studies of context-dependent cells, each verified by deletion %
(Section~\ref{sec:cases}).
\item A control that separates what the map contributes from what the \bpsom{} training signal
contributes, and a report of the limits we found (Sections~\ref{sec:results} and~\ref{sec:limits}).
\end{itemize}

\section{Related work}

\citet{weijters1995bpsom} introduced the \bpsom{} algorithm; later work showed that it
reduces overfitting \citep{weijters1997avoiding} and tends to yield near-discretely behaving
hidden units and map cells from which
rules can be read \citep{weijters1998interpretable,weijters1999interpreting}. All of this work used
small multilayer perceptrons trained from scratch. We keep the algorithm and change its use: the
network that is analysed is frozen, and \bpsom{} trains a probe.

Probes read properties from representations \citep{tenney2019bert,belinkov2022probing}.
\citet{hewitt2019designing} showed that a probe can learn a task by itself, and proposed control
tasks. Our controls are of a different kind: an identical probe of which the map is fitted 
but sends no
training signal, and targeted interventions (deletions) on the input.

Selecting input tokens that explain a decision goes
back to \citet{lei2016rationalizing}; \citet{deyoung2020eraser} evaluate such rationales by
removing them. Whether attention weights serve as explanations is disputed \citep{jain2019attention}.
Our evidence vectors are a rationale model on top of a frozen encoder; the map adds discrete units
shared across sentences. Anchors \citep{ribeiro2018anchors} are high-precision rules over input
tokens for one prediction at a time; class cells are rules over cells that hold for the whole data set.

Other work looks for discrete units in representations. \citet{dalvi2022discovering} cluster BERT's token
representations and align the clusters with linguistic concepts. Sparse autoencoders learn an
overcomplete dictionary of features without supervision \citep{bricken2023monosemanticity,cunningham2024sparse}.
Our units are supervised by a task and far fewer (400 cells); they answer the narrower question
which token states matter for one decision.

Causal analyses of agreement in language models intervene on inputs or
activations and read the effect from the model's output \citep{linzen2016assessing,vig2020investigating}.
We use input interventions throughout, as well as interventions on the model's own output where the model has one for the task (GPT-2).

\section{Method}
\label{sec:method}

\begin{figure}[!ht]
\centering
\begin{tikzpicture}[font=\small, >={Stealth[length=2mm]}, node distance=7mm,
  box/.style={draw=black!55, rounded corners=2pt, align=center, inner sep=4pt, minimum height=8mm},
  frozen/.style={box, fill=black!8}, lab/.style={font=\footnotesize, align=center, text=black!70}]
\node[frozen] (lm) {frozen\\Transformer};
\node[box, right=of lm] (x) {token state\\$x_t^{\ell}$};
\node[box, right=of x] (h) {hidden layer\\$h_t=\sigma(Wx_t^{\ell}+b)$};
\node[box, right=of h] (z) {evidence\\$z_t=Vh_t$};
\node[box, right=of z] (y) {sentence\\$\sum_t z_t + c$};
\draw[->] (lm) -- (x); \draw[->] (x) -- (h); \draw[->] (h) -- (z); \draw[->] (z) -- (y);
\node[below=12mm of h, inner sep=0pt] (som) {\tikz{
  \fill[blue!55] (0.4,0.6) rectangle (0.8,0.8); \fill[orange!80] (1.4,0.2) rectangle (1.6,0.4); \fill[black!18] (1.0,0.8) rectangle (1.2,1.0);
  \draw[step=2mm, black!45, very thin] (0,0) grid (2.0,1.2);}};
\node[lab, left=2mm of som] {SOM, $20\times20$ cells\\shared by all layers};
\draw[->] ([xshift=-3mm]h.south) -- node[lab, left] {best-matching cell} ([xshift=-3mm]som.north);
\draw[->, dashed] ([xshift=3mm]som.north) -- node[lab, right] {pull to nearest reliable\\cell of own label ($\alpha$)} ([xshift=3mm]h.south);
\draw[->, black!60] (y.south) |- (som.east);
\node[lab, anchor=north west] at ([xshift=4mm, yshift=-1mm]som.east) {the sentence class labels the cells\\of the tokens with evidence};
\end{tikzpicture}
\caption{The probe. Token states of a frozen model pass through one hidden layer; every token emits an
evidence vector, and the sentence is classified from the sum. A self-organising map is fitted to the
hidden layer. A token with evidence counts for its sentence's class on the map, any other token for a
neutral class. With $\alpha > 0$ (\bpsom{}) each token is pulled towards the nearest reliable cell of its own
label; with $\alpha = 0$ (control) the dashed arrow is absent.}
\label{fig:schema}
\end{figure}
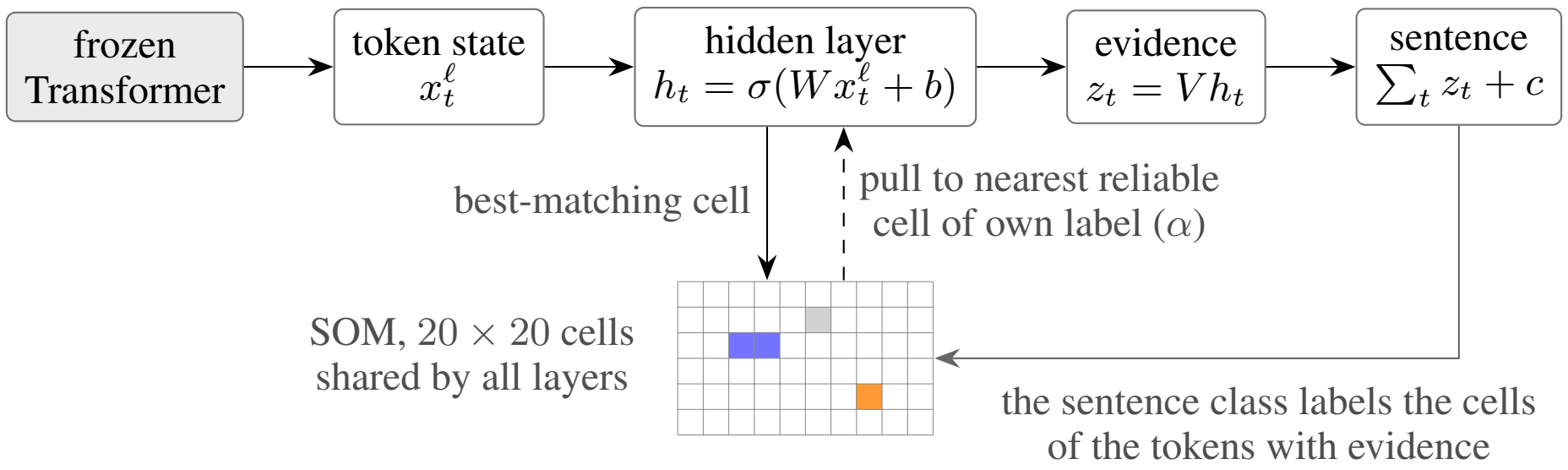

Figure~\ref{fig:schema} gives an overview.

The probe is a network with one hidden layer on top of the frozen model. Let $x_{t}^{\ell}$ be the hidden state of token $t$ at layer $\ell$ of a frozen
model, standardised per layer and dimension on the training data. One probe is shared by all layers:
\begin{align}
h_t &= \sigma(W x_t^{\ell} + b), \qquad h_t \in (0,1)^{128}\\
z_t &= V h_t, \qquad\qquad\;\; z_t \in \mathbb{R}^{K}
\end{align}
where $K$ is the number of classes. The evidence vector $z_t$ has no bias. A sentence $s$ is
classified from the sum of its tokens' evidence at one layer, $y_s = \arg\max (\sum_{t \in s} z_t + c)$,
with one global bias $c$. The loss is the cross-entropy of the sentence prediction plus an L1
penalty on the centred evidence, $\lambda \,\mathrm{mean}\,|z_t - \bar z_t|$, with $\lambda = 0.01$.
A token \emph{has evidence} if the difference between its two largest evidence values exceeds a
margin $m$.

A SOM is a $20 \times 20$ grid of \emph{cells}; each cell $c$ has a prototype vector $v_c$ in the space
of the hidden layer. A token at a given layer is \emph{in} the cell whose prototype is nearest to its
hidden vector $h_t$, so the cells partition the hidden space and every token state falls in exactly
one. The map is fitted to the hidden vectors of all layers during training (learning rate from 0.20
to 0.05, neighbourhood radius from 2 to 0). For the map, a token with evidence counts for the class of its sentence, and
a token without evidence counts for an extra \emph{neutral} class. After every epoch each cell is
labelled with the most frequent class among its training tokens (all layers pooled); its
\emph{reliability} is the share of that class.

The \bpsom{} signal lets the map shape the hidden layer. During training, each token looks up the nearest cell that carries the
token's own label and has reliability of at least 0.95. If there is one, with prototype $v$ and
reliability $r$, the gradient $g$ that back-propagation delivers at $h_t$ is replaced by
\begin{equation}
(1-\alpha)\, g \;-\; \alpha\, r\,(v - h_t)/N
\end{equation}
with $N$ the number of tokens in the batch and $\alpha = 0.25$. This pulls the token towards a cell
of its own kind, including the neutral kind. With $\alpha = 0$ the map is fitted and labelled in the
same way but has no influence on the probe. We call this the \emph{control}; it is a SOM on top of
an ordinary evidence probe.

After training, a \emph{class cell} is a cell labelled
with a task class at reliability of at least 0.85 and with at least 20 training tokens. In addition
we compute a \emph{cell table}: the mean evidence vector of the training tokens of each cell. The
cell table classifies a sentence from the cells of its tokens alone. Its agreement with the probe
measures how much of the probe the 400 cells retain.

In a first version of the method a token with evidence counted for the class its
own evidence pointed to. That criterion lets a frequent ambiguous word, such as \emph{what}, form a
cell that is reliable by its own evidence while its sentences belong to many classes. Appendix~\ref{app:criterion}
compares the two criteria; all results below use the sentence class.

\section{Experimental setup}
\label{sec:setup}

We use BERT-base uncased \citep{devlin2019bert} for the classification tasks
and GPT-2 small \citep{radford2019language} for agreement, both frozen. 

We test the BP-SOM probe with BERT on three classification tasks and a set of synthetic tasks, and with GPT-2 on an agreement task.
BERT is probed with \emph{SST-2} \citep{socher2013recursive,wang2019glue}, a binary sentiment classification task, full training
set (762k wordpiece tokens), 872 development sentences; \emph{TREC} \citep{li2002learning}, a six coarse question classification task---we hold out 10\% of the training set (546 questions) as development data and do
not touch the test set; and \emph{MNLI} \citep{williams2018broad}, a three-label inference task (entailment, contradiction, neutral) with 20,000 training pairs and 2,000 matched
development pairs. BERT is also probed with \emph{synthetic tasks} that are based on a known rule that may or may not be re-discovered by the probe; they are described in more detail in
Section~\ref{sec:synth}. GPT-2 is probed with a synthesized task generated for this study, \emph{Agreement}: 8,000 training and 2,000 development prompts of the form
\emph{The} (adjective) noun (preposition \emph{the} (adjective) noun)$^{0\text{--}2}$, built from 60 nouns
that are single tokens both in singular and plural. Here, the class of a prompt is GPT-2's own preference: whether it gives more probability to the plural verbs \emph{are,
were, have} than to the singular verbs \emph{is, was, has} as next token. GPT-2 prefers the correct
number in 97.8\% of the development prompts; relatively harder cases contain distractors such as \emph{The pilot in front of the managers}.

One probe and one map are trained on the token states of several or all layers at once, without the special tokens. For TREC and agreement these are the embedding layer and all twelve layers. For SST-2 the states of all layers do not fit in memory, so there, and for the synthetic tasks and MNLI, we use the embedding layer and layers 2, 5, 8, 10 and 12. Tables report layer 10, which is present in every run and at which the probe is within half a point of its best accuracy on SST-2 and TREC; Figure~\ref{fig:layers} shows the other layers. 

Probes are trained with Adam at learning rate 0.001, in batches of 64 sentences at one layer, for 12 epochs
(SST-2, MNLI) or 20 epochs (TREC, agreement, synthetic). The margin is $m = 1.0$, and $m = 0.15$ for MNLI,
where a pair has about 37 tokens and the evidence per token is small. Every configuration is run with
three seeds for \bpsom{} ($\alpha = 0.25$) and for the control ($\alpha = 0$), except MNLI (one seed).
We report means over seeds and say so where seeds show high variance.

For class cells we measure the share of development tokens in them; their
\emph{precision}, the share of those tokens whose cell class is the class of their sentence; the share
of sentences \emph{decided}, those in which one class has a strict majority among the class-cell tokens;
and the accuracy of that vote. As a reference we take, per run, the same number of development tokens
with the largest evidence margin under the same probe (\emph{top-evidence tokens}).

Interventions test whether the tokens in class cells matter to the decision. In every development sentence with $n \geq 1$ tokens in class cells we
remove $n$ tokens from the input, by replacing them with the mask token or by deleting them, run the
frozen model again and let the probe read the sentence again. We compare the class-cell tokens with $n$
random tokens of the same sentence (mean of five draws). For agreement we instead swap the grammatical
number of the nouns among the selected tokens and delete the other selected tokens, or delete them all, and read the effect from GPT-2's
next-token distribution; the probe plays no part in the measurement.

\section{Results}
\label{sec:results}

\subsection{Synthetic tasks with a known rule}
\label{sec:synth}

We first check the method where the rule is known. Carrier sentences are SST-2 phrases (8,000 for
training, 2,000 for development) whose sentiment label is ignored. Into each one we insert, with a fixed probability, one of four fruit words (set A) at a random position, and independently, with a fixed probability, one of four weekdays (set B). A sentence can thus contain both, one, or neither.
The class is a function of the two insertions: \emph{lex}, the sentence has an A word (B is a distractor);
\emph{and}, it has both; \emph{xor}, it has exactly one. Insertion probabilities are chosen so that the
classes are balanced. Table~\ref{tab:synth} gives the results at layer 10; the other layers show the
same pattern unless stated otherwise.

\begin{table}[!ht]
\caption{Synthetic tasks, layer 10, development data, means of three seeds. A dash: fewer than three
class cells in every run but one (see text).}
\label{tab:synth}
\centering\small
\begin{tabular}{lrrrrrr}
\toprule
 & \multicolumn{2}{c}{lex} & \multicolumn{2}{c}{and} & \multicolumn{2}{c}{xor}\\
 & \bpsom{} & control & \bpsom{} & control & \bpsom{} & control\\
\midrule
Probe accuracy & .975 & .939 & .962 & .903 & .789 & .765\\
A words with evidence (\%) & 100 & 100 & 100 & 100 & 60 & 75\\
B words with evidence (\%) & 69 & 77 & 100 & 100 & 48 & 68\\
Other tokens with evidence (\%) & 8 & 36 & 31 & 44 & 2 & 24\\
Cell table: accuracy & .985 & .978 & .968 & .909 & .776 & .753\\
Cell table: agreement & .98 & .93 & .97 & .86 & .88 & .76\\
\midrule
Class cells & 10 & 12 & -- & -- & 2 & 2\\
Tokens in class cells (\%) & 3.7 & 4.0 & -- & -- & 1.6 & 1.7\\
Precision (\%) & 99 & 99 & -- & -- & 92 & 90\\
Sentences decided (\%) & 52 & 52 & -- & -- & 22 & 22\\
Vote accuracy & .992 & .989 & -- & -- & .926 & .900\\
\bottomrule
\end{tabular}
\end{table}

In \emph{lex} and
\emph{and} the probe marks every A word as evidence, and in \emph{and} also every B word. The difference
between \bpsom{} and the control is in the remaining tokens, which are no part of the rule and should therefore not be found to carry evidence. In the case of
\emph{lex}, 8\% of them carry evidence with \bpsom{} against 36\% in the control; in \emph{xor} 2\%
against 24\%, in \emph{and} 31\% against 44\%. The cell table agrees with the \bpsom{} probe on 97--98\%
of the sentences in \emph{lex} and \emph{and}, against 86--93\% for the control, and the \bpsom{} probe is itself the more accurate one in all three tasks.

Class cells appear where a single token decides, and only there. In \emph{lex} about ten
cells become class cells, in all runs but one all of them for the class ``has A''. They hold the A
words: 3.7\% of the tokens, 99\% precise, deciding the 52\% of the sentences that contain an A word.
No cell stands for the other class, as no token signals the absence of a fruit word. In \emph{and} no
single token is reliable for the class of its sentence (an A word is in a positive sentence in 71\% of
the cases, below the threshold of 85\%), and the criterion returns almost nothing: zero to two class
cells in five of the six runs, deciding under 1\% of the sentences. 
The rule of \emph{and} is in
the evidence and in the cell table, but it is a conjunction, and a list of single class cells cannot state it.
Section~\ref{sec:cases} looks at two cases in real data where a second token decides the cell of the first.

\emph{Xor}, in contrast, shows what the probe cannot do. The evidence probe sums evidence per token, so it
can only solve \emph{xor} if the vector of an A word tells whether a B word is in the sentence. At
layer 0 it cannot (accuracy .50--.54); from layer 2 on the probe reaches .77--.82, well short of the
rule. Each \bpsom{} run then has two class cells, one per class, 92\% precise and deciding 22\% of the
sentences; the control is similar. 

\subsection{Sentiment and question classification}

\begin{table}[!ht]
\caption{Layer 10, development data, means of three seeds. Agreement is between the cell table and
the probe.}
\label{tab:main}
\centering\small
\begin{tabular}{lrrrr}
\toprule
 & \multicolumn{2}{c}{SST-2} & \multicolumn{2}{c}{TREC}\\
 & \bpsom{} & control & \bpsom{} & control\\
\midrule
Probe accuracy & .860 & .853 & .929 & .885\\
Tokens with evidence (\%) & 18 & 46 & 28 & 42\\
Function words with evidence (\%) & 5 & 36 & 9 & 31\\
Cell table: accuracy & .844 & .826 & .895 & .859\\
Cell table: agreement & .90 & .85 & .92 & .86\\
\midrule
Class cells & 25 & 13 & 22 & 16\\
Tokens in class cells (\%) & 2.6 & 2.6 & 6.5 & 5.8\\
Precision (\%) & 90 & 90 & 96 & 97\\
Sentences decided (\%) & 42 & 42 & 59 & 49\\
Vote accuracy & .913 & .915 & .978 & .985\\
\midrule
\multicolumn{5}{l}{\emph{Top-evidence tokens, same number}}\\
Precision (\%) & 91 & 92 & 97 & 98\\
Sentences decided (\%) & 44 & 44 & 59 & 50\\
\bottomrule
\end{tabular}
\end{table}

Table~\ref{tab:main} gives the main figures on the SST-2 and TREC classification tasks. Class cells are precise and few. On average, about 20 of the 400 cells become class cells. Their
tokens agree with the class of the sentence in 90\% of the cases on SST-2 and 96--97\% on TREC. They
cover a small share of the tokens (3\% and 6\%) but decide 42\% and 49--59\% of the sentences, at a voting
accuracy well above that of the probe on all sentences.

\begin{figure}[!ht]
\centering
\includegraphics[width=\linewidth]{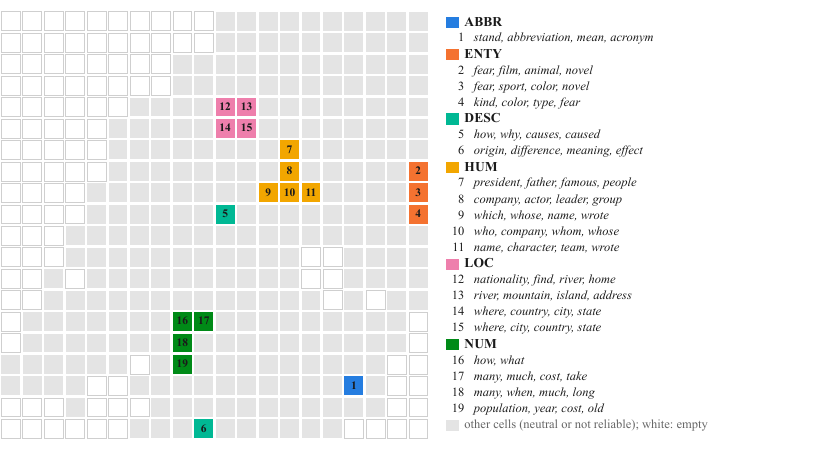}
\caption{The map of one TREC run (\bpsom{}, seed 1). The 19 class cells are numbered and coloured by class;
the list gives the most frequent wordpieces among the training tokens of each cell at layers 5--12. Cells
of one class lie together. Cell 16 is the numeric cell of \emph{how} (Section~\ref{sec:cases}).}
\label{fig:map}
\end{figure}

\begin{figure}[!ht]
\centering
\includegraphics[width=\linewidth]{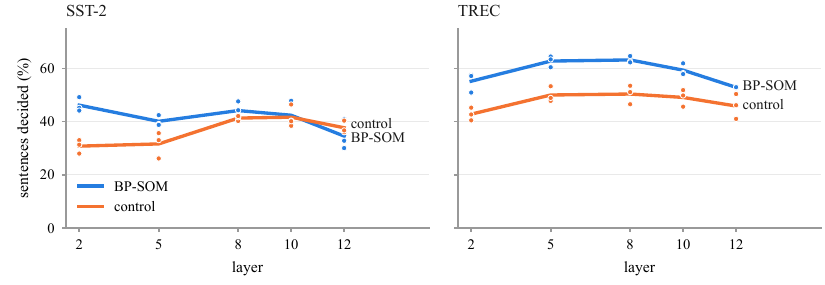}
\caption{Share of development sentences decided by class cells, per layer. Lines: means of three seeds;
dots: seeds.}
\label{fig:layers}
\end{figure}

Figure~\ref{fig:map} shows the map of one TREC run with the content of its class cells: typically, question words and nouns that name the kind of answer asked for (\emph{president}, \emph{country}, \emph{population}).
Figure~\ref{fig:layers} shows the share of sentences decided at layers 2, 5, 8, 10 and 12: on TREC \bpsom{} is above
the control at every layer, on SST-2 only at the lower layers.

The comparison with the control (where the SOM does not play a part in training the probe and is only self-organizing) separates the effect of the
training signal from the effect of having a map. On both tasks the signal makes the probe sparser:
on SST-2 it marks 18\% of the tokens as evidence where the control marks 46\% (TREC: 28\% against
42\%), and 5\% of the function words where the control marks 36\%. The cell table agrees more often with the probe (90\% against 85\%
on SST-2, 92\% against 86\% on TREC). Both differences hold in each of the three seeds. On TREC \bpsom{}
also decides more sentences (59\% against 49\%) and has a class cell for every class, where the control
lacks a class cell for one or two of the six classes in every seed. On SST-2 the class cells of the
two models are equivalent. The probe accuracy on TREC is higher with \bpsom{} in all three seeds, but
repeating a control run with the same seed changed its accuracy by up to 0.04, so we do not claim
this difference.

\begin{figure}[!ht]
\centering
\includegraphics[width=\linewidth]{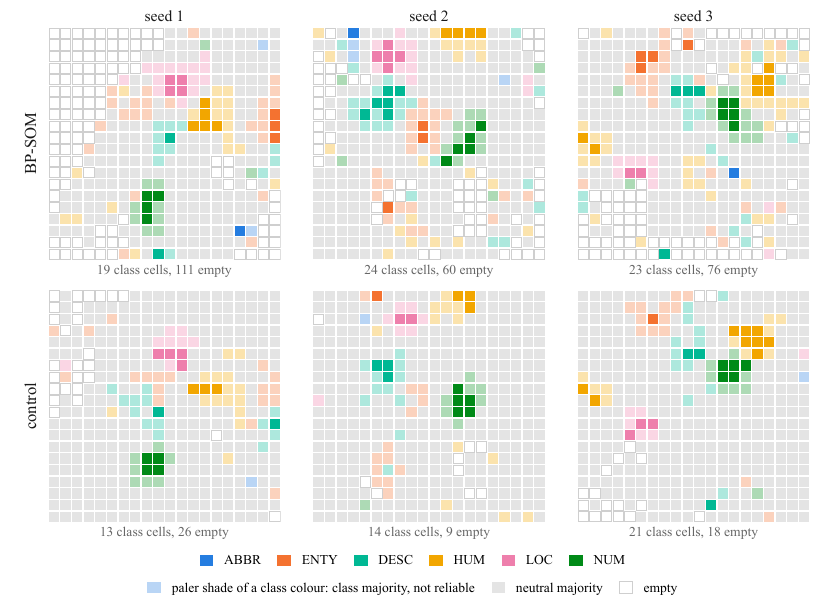}
\caption{The maps of the six TREC runs: \bpsom{} (top) and control (bottom), three seeds. Full colour:
class cells. Paler shade: cells whose most frequent label is a class but that are below the
reliability or support threshold. Grey: cells whose tokens mostly carry no evidence. White: cells
that hold no training token.}
\label{fig:maps}
\end{figure}

Figure~\ref{fig:maps} puts the six TREC maps side by side. Both models start from the same map for a
given seed, and the regions of a class end up in similar places. The difference is in how the map is
used. With \bpsom{} the hidden vectors are pulled towards the cells of their class, and the tokens
gather in fewer cells: 60 to 111 of the 400 cells stay empty, against 9 to 26 in the control. More
of the cells in use have a class as their most frequent label (98 to 123 against 66 to 75), and the
rest of the control map is filled with cells whose tokens mostly carry no evidence.

Table~\ref{tab:interv} shows that the tokens in class cells matter to the
probe's decision. Masking them flips the prediction in 18\% (SST-2) and 38\% (TREC) of the affected
sentences, against 7\% for random tokens; deletion gives the same picture. The effect transfers: on
SST-2, masking the class-cell tokens of one model flips the prediction of the \emph{other} model's probe in 17\%
of the sentences, against 7\% for random tokens. The class cells thus pick tokens that matter to probes
trained independently on the same frozen states.

\begin{table}[!ht]
\caption{Share of sentences (\%) whose probe prediction flips when the tokens in class cells, or the same
number of random tokens, are removed from the input. Layer 10, three seeds.}
\label{tab:interv}
\centering\small
\begin{tabular}{llrr}
\toprule
Task, edit & Model & class cells & random\\
\midrule
SST-2, mask & \bpsom{} & 18 & 7\\
 & control & 16 & 6\\
SST-2, delete & \bpsom{} & 17 & 4\\
 & control & 18 & 5\\
TREC, mask & \bpsom{} & 38 & 7\\
 & control & 36 & 9\\
\bottomrule
\end{tabular}
\end{table}

Cells can also serve as the conditions of an induced rule list. On TREC a greedy rule list over single cells at layer 10 (``if the question
has a token in cell $c$, predict class $k$'') reaches a development accuracy of 0.86--0.88 with 63--70
rules in all six runs. The same learner over wordpieces reaches 0.745 with 133 wordpiece-specific rules. A cell is a more
general condition than a word, because the cell of a word depends on its context
(Section~\ref{sec:cases}). Adding conjunctions, order or negation of cells to the rule language does
not improve the lists.

\section{A decoder: agreement in GPT-2}
\label{sec:gpt}

The approach carries over to a transformer decoder when the class is the model's own next-token preference. Two
things change compared to the encoder setting. A token sees only its left context, so the map describes what is available at each
position for the prediction that follows. Also, the model has its own read-out for the task, so
interventions can be scored on the model's output.

Recall the task: for prompts such as \emph{The pilot in front of the managers}, the probe has to predict, from the states of the prompt's tokens, whether GPT-2 prefers a plural or a singular verb as the next word. The probe reaches 0.98 accuracy at every layer, including the embedding layer: the subject noun alone predicts GPT-2's choice in these prompts, so probe accuracy says nothing about where GPT-2 computes agreement. The class cells hold the nouns. With the control, 95--100\% of the class-cell tokens are
nouns at every layer, the cells are 98\% precise and decide 99\% of the prompts.

\begin{table}[!ht]
\caption{Share of prompts (\%) in which GPT-2's own preference between plural and singular verbs flips
when the tokens in class cells, or the same number of random tokens, are edited. Layer 10.}
\label{tab:gpt}
\centering\small
\begin{tabular}{lrrrr}
\toprule
 & \multicolumn{2}{c}{swap number} & \multicolumn{2}{c}{delete}\\
 & cells & random & cells & random\\
\midrule
control (3 seeds) & 96 & 27 & 49 & 25\\
\bpsom{}, seeds 2, 3 & 96 & 27 & 50 & 25\\
\bpsom{}, seed 1 & 83 & 34 & 65 & 28\\
\bottomrule
\end{tabular}
\end{table}

Table~\ref{tab:gpt} lists the effects of the interventions. Swapping the number of the nouns in class cells flips
GPT-2's preference in 96\% of the prompts; doing the same to random tokens (a noun is swapped, any other token is deleted) does so in 27\%. Deleting the class-cell tokens flips 49\%, against 25\%.
Deletion is the weaker edit here, because a prompt without its subject noun leaves GPT-2 near
indifference, whereas a swap gives it the opposite evidence.

\begin{figure}[!ht]
\centering
\includegraphics[width=\linewidth]{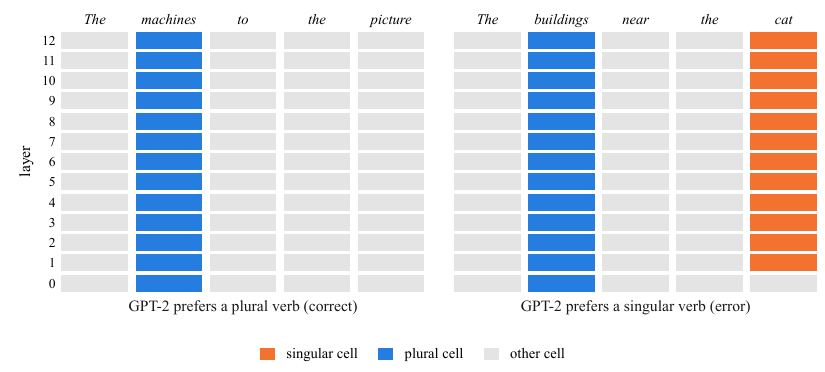}
\caption{The class of the cell of every token at every layer for two GPT-2 prompts with a plural subject
and a singular attractor (control, seed 1). Left: GPT-2 prefers a plural verb, and only the subject is in a
class cell. Right: GPT-2 prefers a singular verb, and the attractor is in a singular cell from layer 1 up.
The right-hand prompt is the clearest of the 44 errors; in most errors the attractor is in no class cell.}
\label{fig:gpt}
\end{figure}

We then ask which tokens of a prompt the class cells hold. The subject noun is in a class cell of its own number
in 99--100\% of the prompts, in every run and at layers 5 and 10. Later nouns (attractors) are almost
never in a class cell (0.4--4\%), whether or not their number equals the subject's: the map treats
them as neutral, in line with GPT-2 choosing the subject's number in 97.8\% of the prompts. The 44
development prompts on which GPT-2 chooses the wrong number are the exception. In all of them the
last noun has the other number, and at layer 10 that noun is in a class cell in 5 to 14 of the 44
prompts (11--32\%, depending on the run), against about 1\% for a last noun of the other number when
GPT-2 is correct. In every one of these cases the class of the cell is the attractor's number, which
is GPT-2's wrong choice. The numbers are small, but the direction is the same in all six runs: when
GPT-2 errs, the attractor is more often represented in the way subjects are. Figure~\ref{fig:gpt} shows a correct prompt and the clearest error.

Training the probe with \bpsom{} adds nothing on this task. It forms fewer class cells
than the control (about 21 against 35) with the same precision, and in one of three seeds its class
cells take in tokens that are not nouns (a third of the class-cell tokens at layers 5--12), which
lowers the swap effect to 83\%.

\section{Case studies: context decides the cell}
\label{sec:cases}

Because one map is shared by all layers, the cell of a token can be compared across layers and across
contexts. We tried to learn rules of the form ``a token in cell $a$ at a lower layer, with a token in
cell $b$ before or after it, is in a class-$k$ cell at a higher layer'' in general. 
We report on two cases, each tested
directly by deleting the context word from the input.

\subsection{\emph{How} and a quantity word}

In TREC, \emph{how} asks for a number when a quantity word follows (\emph{how many, how long}) and
mostly for a description otherwise. Of the 442 training tokens of \emph{how} that are followed by one
of 18 quantity words, 99--100\% are in a cell of the numeric class at layer 8, in all six runs. Of the
257 other tokens of \emph{how}, 94--97\% are in a description cell.

\begin{table}[!ht]
\caption{\emph{How} followed by a quantity word (442 tokens): share (\%) in a cell of the numeric class at
layer 8, without an edit and after deleting the quantity word, the token after it, or a random token.
Last column: share in a description cell after the quantity word is deleted.}
\label{tab:how}
\centering\small
\begin{tabular}{lrrrrr}
\toprule
 & & \multicolumn{3}{c}{deleted} & \\
\cmidrule(lr){3-5}
Run & no edit & quantity word & neighbour & random token & then in DESC\\
\midrule
\bpsom{}, seed 1 & 99 & 10 & 98 & 99 & 51\\
\bpsom{}, seed 2 & 100 & 30 & 100 & 100 & 48\\
\bpsom{}, seed 3 & 100 & 21 & 100 & 99 & 52\\
control, seed 1 & 100 & 22 & 100 & 100 & 74\\
control, seed 2 & 99 & 18 & 99 & 99 & 61\\
control, seed 3 & 100 & 34 & 99 & 100 & 56\\
\bottomrule
\end{tabular}
\end{table}

\begin{figure}[!ht]
\centering
\includegraphics[width=\linewidth]{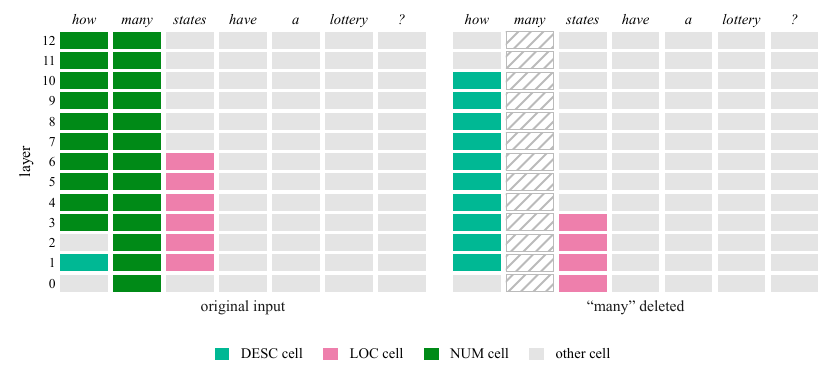}
\caption{The class of the cell of every token at every layer for one TREC question (\bpsom{}, seed 1), and
for the same question with \emph{many} deleted from the input. With \emph{many}, \emph{how} is in a numeric cell
from layer 3; without it, in a description cell at layers 1 to 10. An example chosen to show the effect;
Table~\ref{tab:how} gives the frequencies.}
\label{fig:how}
\end{figure}

Figure~\ref{fig:how} shows one question, and Table~\ref{tab:how} the deletion test for all of them. Deleting the quantity word takes 66--90\% of these tokens
out of the numeric class, and about half to three quarters of them land in a description cell, the
majority class of \emph{how} without a quantity word. Deleting the neighbouring token or a random token takes
out at most 2\%. The other tokens of \emph{how} never move to the numeric class under any deletion.
The models differ at layer 2: in the control all tokens of \emph{how} are in neutral cells there,
while \bpsom{} already has \emph{how} without a quantity word in a description cell and \emph{how} with
one in a neutral cell.

\subsection{Negation}

For SST-2 we take words whose tokens are mostly in class cells of one polarity at layer 10 (such as
\emph{poor}, \emph{warm}, \emph{stupid}), and look at their occurrences within four tokens after a negator
(\emph{not, no, never, n't}, \dots; 75--123 occurrences per run). Such a word is in a cell of its own
polarity in 12\% of the cases. When the negator is deleted from the input this rises to 54\%; when
the same number of tokens before the negator, or random tokens, are deleted it stays at 11--13\%. In
none of the six runs does a negated polar word fall in a cell of the opposite class, with or without
an edit.

\begin{figure}[!ht]
\centering
\includegraphics[width=\linewidth]{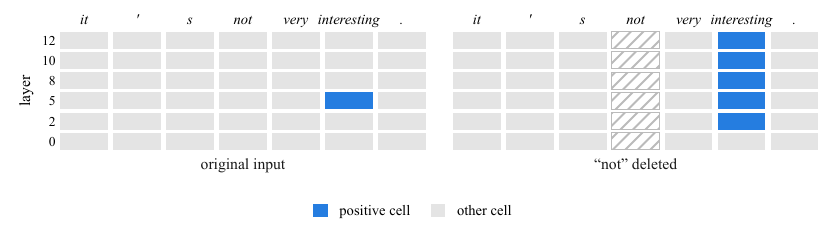}
\caption{As Figure~\ref{fig:how}, for an SST-2 sentence (\bpsom{}, seed 1) and the same sentence with
\emph{not} deleted. With the negator, \emph{interesting} is in a positive cell at layer 5 only and no token is in a
negative cell; without it, \emph{interesting} is in a positive cell from layer 2 up. An example chosen to show
the effect.}
\label{fig:neg}
\end{figure}

Figure~\ref{fig:neg} shows an example. %
The
negator removes the polar word from its polarity cell, and the evidence for the opposite class is
not carried by that word. The pattern is the same for \bpsom{} and the control, which suggests that it
is a property of the frozen states. It contrasts with \emph{how}, where the context word moves the token to a
cell of another class.

\begin{figure}[!ht]
\centering
\includegraphics[width=\linewidth]{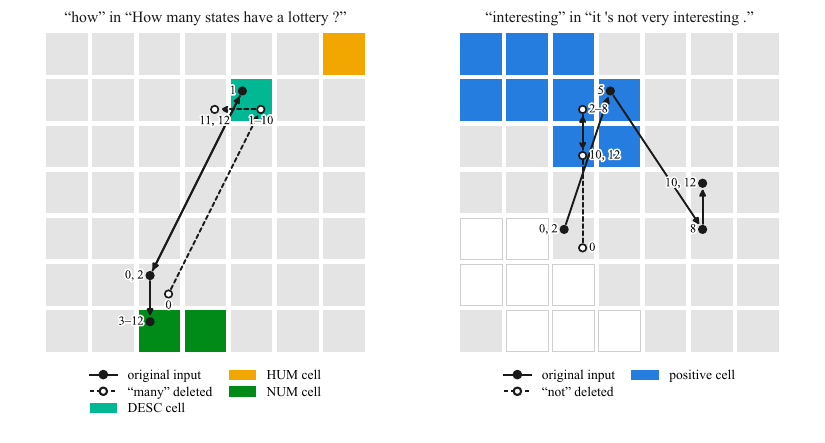}
\caption{Paths of one token over the map (\bpsom{}, seed 1; a part of 7 by 7 cells is shown), for the
sentences of Figures~\ref{fig:how} and~\ref{fig:neg}. A marker is a cell the token is in, the numbers are the layers at
which it is there, the arrows give the order. Markers of the two paths are shifted apart within a cell.
For SST-2 the probe was trained at layers 0, 2, 5, 8, 10 and 12 only.}
\label{fig:paths}
\end{figure}

Figure~\ref{fig:paths} draws the two examples on the map itself. Because
all layers share one map, a token has a path: the cell it is in at each layer. With and without the
context word the path starts in the same cell at layer 0, where the token state does not yet depend
on the other words, and then splits. \emph{How} visits a description cell at layer 1 in both versions.
Followed by \emph{many} it returns and settles in a numeric cell from layer 3 on; with \emph{many}
deleted it stays in the description cell up to layer 10. \emph{Interesting} after \emph{not} passes through a positive cell at layer 5 and ends in
neutral cells; with \emph{not} deleted it is in positive cells from layer 2 on.

\section{Limits}
\label{sec:limits}

The first limit is relational tasks. On MNLI the probe reaches 0.57 (\bpsom{}) and 0.58 (control) accuracy at
layer 10, against a majority baseline of 0.35, and no cell qualifies as a class cell in either model.
A sum of token evidence cannot express a relation between a premise and a hypothesis. With the first
reliability criterion the only class cells were contradiction cells holding negation words and
quantifiers of the hypothesis, the known annotation artefact \citep{gururangan2018annotation}.

Second, the map does not improve on the probe in terms of classification performance. Class cells and top-evidence tokens are equally
precise. The case for the map is that it is a discrete, shared and inspectable description, and that
it supports crude forms of rule induction and statements such as those of Section~\ref{sec:cases}.

Third, the \bpsom{} training signal is not uniformly useful. It makes the probe sparser and the cell table
more faithful on SST-2 and TREC, improves coverage on TREC, and does nothing on agreement.

Fourth, the probe is not a model of the transformer it is probing. On the classification tasks BERT is frozen and has no output
for the task; interventions are scored by the probe, and by a second probe trained independently.
Only for GPT-2 is the effect read from the model itself. Deletion also changes the input in ways
other than removing one word's contribution; the comparison with deleting neighbouring or random
tokens controls for this only in part.

Finally, the scale of our study is small: %
one model per task
family, and English only. 

\section{Conclusion}

A \bpsom{} probe turns the token states of a frozen Transformer into a small set of labelled cells.
The cells that reliably belong to one class select tokens that are precise for the class and of which the
removal changes the decision, and in the example case in which we probed GPT-2 they select the tokens of which the grammatical number determines
the model's own output. The shared map makes it possible to state, and to test by deletion, how
context changes the cell of a word. The training signal that gave \bpsom{} its name contributes a
sparser probe and a more faithful map on two of three tasks, and no better class cells than a map
fitted without it, in terms of classification performance. Future work should compare the cells with features of sparse autoencoders trained
on the same states, and replace the additive probe by one that can express relations between tokens.

\FloatBarrier
\bibliographystyle{plainnat}
\bibliography{references}

\appendix
\section{The reliability criterion}
\label{app:criterion}

Table~\ref{tab:criterion} compares the two ways of counting a token with evidence on the map: for the
class its own evidence points to (\emph{evidence}), or for the class of its sentence (\emph{sentence}).
Under the evidence criterion \bpsom{} forms class cells for frequent ambiguous words; on TREC a cell
with the question word \emph{what} is reliable by its own evidence, while only 62\% of the tokens in class cells belong to
sentences of the cell's class. The sentence criterion removes such cells. Its cost is coverage on
SST-2, where the share of decided sentences falls from 67\% to 42\%, at a gain of three points in
precision.

\begin{table}[!ht]
\caption{Class-cell precision and share of sentences decided (\%) under the two reliability criteria,
each with models trained under that criterion. Layer 10, three seeds.}
\label{tab:criterion}
\centering\small
\begin{tabular}{llrrrr}
\toprule
 & & \multicolumn{2}{c}{precision} & \multicolumn{2}{c}{decided}\\
Task & Model & evid. & sent. & evid. & sent.\\
\midrule
SST-2 & \bpsom{} & 87 & 90 & 67 & 42\\
 & control & 87 & 90 & 55 & 42\\
TREC & \bpsom{} & 62 & 96 & 61 & 59\\
 & control & 93 & 97 & 62 & 49\\
Agreement & \bpsom{} & 73 & 98 & 91 & 98\\
 & control & 95 & 98 & 95 & 99\\
\bottomrule
\end{tabular}
\end{table}

\end{document}